\documentclass[11pt]{article}

\usepackage[preprint]{acl}

\usepackage{times}
\usepackage{latexsym}
\usepackage{amsmath}
\usepackage{amssymb}
\usepackage{algorithm}
\usepackage{algpseudocode}
\usepackage{xcolor}
\usepackage[skins,breakable]{tcolorbox}
\usepackage{array,booktabs}
\usepackage{placeins}

\usepackage[T1]{fontenc}

\usepackage[utf8]{inputenc}

\usepackage{microtype}

\usepackage{inconsolata}

\usepackage{graphicx}

\definecolor{BayesPromptBlue}{HTML}{315C78}
\definecolor{BayesPromptLight}{HTML}{F4F8FB}
\definecolor{BayesPromptRule}{HTML}{D4E0E8}
\newcounter{prompt}
\newcommand{\promptvar}[1]{\texttt{<#1>}}

\title{BayesReAct: A Sequential Decision-Making Framework for LLM Agents}

\author{Haoting Zhang \\
  Amazon \\
  \texttt{htizhang@amazon.com}
  \And
  Shekhar Jain \\
  Amazon \\
  \texttt{shekhajt@amazon.com}}

\begin{document}
\maketitle
\begin{abstract}
In many applications, LLM agents make sequences of decisions while evidence accumulates and
the relevant task state remains uncertain. ReAct grounds these decisions in
observations, but leaves the organization of accumulated evidence and the
comparison of candidate actions to free-form reasoning. Motivated by
large-scale operational analytics for supply chains in e-commerce, we propose BayesReAct, an
implicit Bayesian framework for LLM agents. BayesReAct maintains a persistent,
evidence-linked qualitative belief state, updates it after each observation,
and uses the updated belief to assess proposed actions before selection. Rather
than compute calibrated posterior probabilities or numerical utilities,
BayesReAct uses structured qualitative proxies for belief update and action
assessment. We evaluate BayesReAct in both industrial applications and on public
benchmarks. Across these settings, BayesReAct achieves favorable performance relative to the compared baseline agents.
\end{abstract}

\section{Introduction}
\begin{figure*}[t]
\centering
\includegraphics[width=\textwidth]{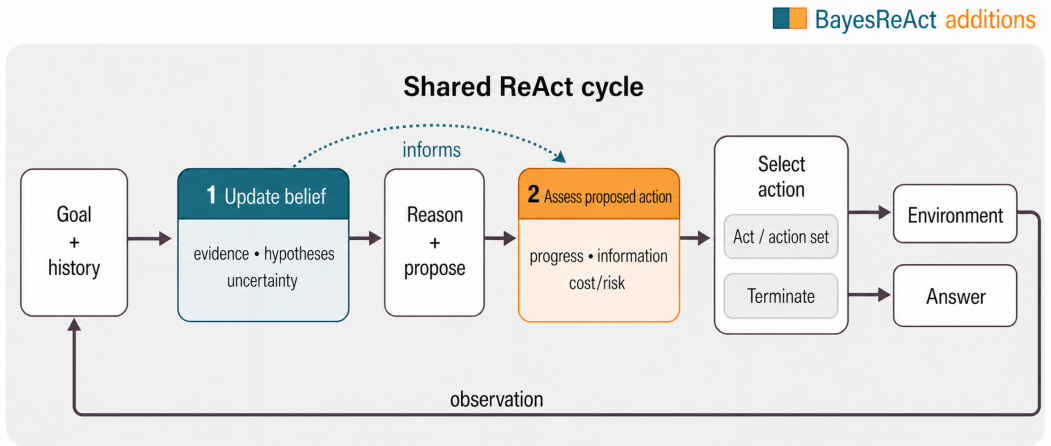}
\caption{Overview of ReAct and BayesReAct. Both share the
reasoning--action--observation loop. BayesReAct additionally updates a
persistent evidence-linked belief after each observation and uses it to
qualitatively assess proposed actions before selection. The added modules are qualitative proxies rather than numerical posterior inference
or expected-utility optimization.}
\label{fig:bayesreact-overview}
\end{figure*}
Large language model (LLM) agents make sequential decisions through repeated interaction: they select
tools or environment actions, observe the outcomes, and use those observations
to choose what to do next \citep{li2025prominent}. In complex analytical and
interactive tasks, evidence may be distributed across database operations or
extended interaction histories. Success therefore depends not
only on executing actions correctly, but also on organizing accumulated
evidence and allowing new observations to revise the current explanation and
next step \citep{englander2026agents}, including whether to gather information,
complete required work, or stop.

Our work is motivated by large-scale operational analytics at a large e-commerce company.
Diagnosing a supply-chain metric change, for example, may require reconciling
multiple data sources, separating aggregate effects of a changing product mix
from performance changes within product groups, and tracing geographic or
upstream contributors \citep{zhao2022supplychainanalytics}. Each result can
change both the leading explanation and the value of the next analysis.
Similar problems arise in scientific discovery \citep{jansen2024discoveryworld}
and software diagnosis, where relevant conditions are only partially observed
and the useful action sequence is not known in advance.

ReAct is a widely used pattern for such tasks
\citep{yao2023react}.  It interleaves reasoning, action, and
observation so that later decisions can incorporate earlier tool outputs.
Nevertheless, empirical studies show that ReAct agents can repeat ineffective
actions, follow inefficient plans, and carry forward errors across multi-step
trajectories \citep{shinn2023reflexion,kim2025reflact}. These failure modes
become especially consequential when observations accumulate over time and
should change the agent's current explanation or next step.

To address these challenges, we propose \emph{BayesReAct}, an implicit
Bayesian sequential decision-making framework for LLM agents.  Drawing on Bayesian belief-state control and the decision-theoretic value of information and computation
\citep{kaelbling1998planning,howard1966information,russell1991metareasoning},
BayesReAct maintains an evidence-linked qualitative belief state that records
objectives, competing hypotheses, findings, and unresolved uncertainty.  Each
observation updates this state before the next action is selected. Conditioned
on the updated belief, BayesReAct qualitatively compares proposed actions in
terms of likely objective progress, decision relevance, remaining completion
obligations, and resource cost. This comparison covers information gathering,
direct execution, termination, and compatible composite actions; reducing
uncertainty is one consideration rather than the sole objective.

Exact posterior inference and numerical utility optimization are generally
unavailable in language-agent environments, and even well-specified
probabilistic belief updates remain difficult for off-the-shelf LLMs
\citep{qiu2026bayesian}. BayesReAct therefore realizes posterior inference and utility optimization \emph{implicitly} through model-authored qualitative proxies while
preserving the sequence from observation to belief update, action assessment,
and action selection. Figure~\ref{fig:bayesreact-overview} summarizes the shared
ReAct cycle and BayesReAct's two additional qualitative commitments.

We evaluate BayesReAct in industrial applications and on public benchmarks spanning
analytical synthesis and state-changing interaction. Across these settings,
BayesReAct achieves favorable overall performance relative to the compared
agents. Mechanism ablations provide the clearest support for persistent belief
update and more limited evidence for belief-conditioned action assessment.
Overall, we contribute a decision-theoretic extension of ReAct, an auditable implicit realization, and evidence across different types of tasks.

\section{Related Work}

ReAct established a general protocol for interleaving language-model reasoning
with actions and observations
\citep{yao2023react}.  Later agent paradigms augment this loop with planning,
tool use, feedback learning, and search \citep{li2025prominent}.  These methods
improve trajectory construction and recovery from errors, but the interaction
protocol itself does not require an agent to maintain a persistent belief
state over competing explanations or to compare feasible actions according to
a common decision criterion.

Textual memory and reflection provide one route to carrying information across
steps.  Reflexion stores verbalized feedback in episodic memory, while Language
Agent Tree Search combines self-reflection with value-guided search
\citep{shinn2023reflexion,zhou2024lats}.  These methods demonstrate the utility
of persistent verbal state, but retaining a summary does not by itself specify
how new evidence changes support among competing explanations.  Classical
planning under partial observability instead conditions a belief over latent
states on the action--observation history \citep{kaelbling1998planning}.
Directly eliciting reliable probabilistic updates from an LLM remains
challenging: controlled evidence shows that off-the-shelf models can plateau
across repeated observations, whereas training on Bayesian-teaching
trajectories improves updating \citep{qiu2026bayesian}.  These findings motivate
an evidence-linked qualitative belief state without assuming a calibrated
posterior.

Decision analysis supplies a complementary account of action choice.
Value-of-information theory values evidence by its expected improvement to a
downstream decision, and rational metareasoning applies this principle to the
selection of internal computations
\citep{howard1966information,russell1991metareasoning}.  Recent LLM work uses
related ideas to allocate inference-time reasoning and documents cases in which
extended reasoning displaces useful interaction
\citep{desabbata2024rational,cuadron2025overthinking}.  Model Discovery Agent
provides a recent explicit Bayesian realization for scientific discovery,
combining computational posterior inference with value-of-information
experiment selection \citep{murphy2026modeldiscovery}.  BayesReAct instead
targets sequential tasks where hypotheses, likelihoods, and utilities cannot be
operationalized numerically, and therefore relies on qualitative proxies.

\section{Methodology}
\label{sec:method}

This section develops BayesReAct at two levels.  Section~\ref{sec:3.1} presents a
normative Bayesian decision-theoretic formulation that specifies two functional
roles: observations update a persistent belief, and subsequent action choice is
conditioned on that belief through downstream utility and cost.  In most
LLM-agent tasks, however, the hypothesis space is not enumerable, calibrated
likelihoods are unavailable, and heterogeneous action consequences lack a
common cardinal utility scale.  Section~\ref{sec:3.2} therefore operationalizes
these roles through structured qualitative proxies rather than numerical
posterior inference or expected-utility optimization. Implementation details are provided in Appendix~\ref{app:implicit-operationalization}.

\subsection{From ReAct to BayesReAct}
\label{sec:3.1}
ReAct interleaves reasoning with actions in an external environment
\citep{yao2023react}.  Let \(g\) denote the visible task
instruction and \(H_t\) the reasoning--action--observation history available at
interaction cycle \(t\).  Let \(r_t\) denote the possibly empty reasoning trace
produced before the next environment interaction.  At each interaction cycle,
a ReAct policy produces \(r_t\) and the next external action \(a_t\):
\begin{equation*}
(r_t,a_t)
\sim
\pi_{\mathrm{ReAct}}(\cdot\mid g,H_t).
\end{equation*}
The environment then returns an observation, and the interaction history is
extended:
\begin{equation}
\begin{aligned}
o_{t+1} &\sim P_{\mathcal E}(\cdot\mid H_t,a_t),\\
H_{t+1} &= H_t\oplus(r_t,a_t,o_{t+1}).
\end{aligned}
\label{eq:react-history}
\end{equation}
Here, \(P_{\mathcal E}\) abstracts a potentially stateful environment, so its
response may depend on the prior interaction history rather than on \(a_t\)
alone.  This interleaving grounds reasoning in observations while
allowing the agent to revise its plan.

Yet the ReAct loop leaves evidence organization and action comparison to
the model's free-form reasoning.  This may be insufficient when tasks require
revising competing explanations and deciding whether to investigate or
complete the task.  To address this gap, we propose
\emph{BayesReAct}.

BayesReAct makes evidence organization explicit by augmenting the ReAct history
with a persistent belief state.  Analogous to belief-state control under partial
observability, this state summarizes what \(H_t\) implies about latent
task-relevant conditions and guides action selection
\citep{kaelbling1998planning}.

Let \(\Theta\) denote the space of task-relevant latent hypotheses, including
unknown facts, competing explanations, and latent causal relations.  The
ideal Bayesian belief at interaction cycle \(t\) is
\begin{equation}
b_t(\theta)
\equiv
P(\theta\mid g,H_t),
\qquad \theta\in\Theta.
\label{eq:bayesreact-belief}
\end{equation}
After executing \(a_t\) and receiving the resulting observation
\(o_{t+1}\), the idealized update is
\begin{equation}
\begin{aligned}
b_{t+1}(\theta)
&\equiv
P(\theta\mid g,H_{t+1})\\
&=
P(\theta\mid g,H_t,r_t,a_t,o_{t+1})\\
&\propto
P(o_{t+1}\mid\theta,g,H_t,r_t,a_t)\\
&\qquad{}\times P(\theta\mid g,H_t,r_t,a_t)\\
&\propto
P(o_{t+1}\mid\theta,g,H_t,a_t)b_t(\theta),
\end{aligned}
\label{eq:bayesreact-update}
\end{equation}
where the proportionality constant normalizes the belief over \(\Theta\).
The second line expands \(H_{t+1}\) using
Equation~\ref{eq:react-history}.  The final proportionality uses two
conditional-independence assumptions:
\[
\begin{aligned}
P(\theta\mid g,H_t,r_t,a_t)
&= P(\theta\mid g,H_t)=b_t(\theta),\\
P(o_{t+1}\mid\theta,g,H_t,r_t,a_t)
&= P(o_{t+1}\mid\theta,g,H_t,a_t).
\end{aligned}
\]
The first equality follows from the modeling assumption that the agent's policy
generates \(r_t\) and \(a_t\) conditional only on \((g,H_t)\).  Once \(g\) and
\(H_t\) are conditioned on, the agent's own reasoning and selected action
provide no additional external evidence about \(\theta\).  The second holds
because the environment responds to the executed action rather than to the
agent's private reasoning trace.
Thus, \(a_t\) conditions the interpretation of \(o_{t+1}\), while
\(o_{t+1}\) supplies the new evidence.  Equations
\ref{eq:bayesreact-belief}--\ref{eq:bayesreact-update} define the
normative role of Bayesian belief update.

Belief update alone does not determine what the agent should do next.
Statistical decision theory formulates a decision problem in terms of a set of
available actions and a utility or loss defined over their consequences
\citep{degroot1970optimal,berger1985statistical}.  Following this convention,
let \(\mathcal A_t\) denote the set of actions available at interaction cycle
\(t\), including termination.  A Bayesian decision maker selects
\begin{equation}
a_t^\star
\in
\arg\max_{a\in\mathcal A_t}
\left\{
\mathbb E_{\theta\sim b_t}
\left[U_g(a,\theta;H_t)\right]-C_t(a)
\right\}.
\label{eq:bayesreact-action}
\end{equation}
Here, \(U_g(a,\theta;H_t)\) is the expected task utility of choosing \(a\) from
history \(H_t\), conditional on the task-relevant latent state \(\theta\).  The
expectation includes uncertainty over later observations and decisions, so
\(U_g\) is not an immediate reward.
Returning a terminal response is treated as one feasible action in
\(\mathcal A_t\); its utility is that of terminating now with a response
supported by the current belief.  The term \(C_t(a)\) denotes the resource cost
of selecting and executing the action.  A terminating action ends the control
loop and produces no further environment observation.  A feasible action
portfolio, possibly ordered or contingent, may likewise be treated as a
composite element of \(\mathcal A_t\).

\subsection{Implicit Belief Update, Action Assessment, and Selection}
\label{sec:3.2}

BayesReAct preserves these normative roles through three qualitative operators.
\textsc{UpdateBelief} maps new evidence to an updated information state,
\textsc{AssessActions} compares feasible actions under that state, and
\textsc{SelectAction} chooses the next action based on the comparison.

\paragraph{Qualitative belief update.}
The ideal belief \(b_t\) is represented by a persistent, structured text record
\(\widetilde b_t\) containing supported and competing explanations, material
uncertainty, objective progress, and evidence provenance.  Its entries are
maintained by the LLM, and the current record is supplied as context for
subsequent action assessment rather than interpreted as a calibrated posterior
\citep{kaelbling1998planning,kim2024qube}.  On receiving
\(o_{t+1}\), \textsc{UpdateBelief} records the new evidence and its provenance.
The LLM assesses whether it strengthens or weakens existing explanations and
updates the relevant entries, including uncertainty and objective progress,
while retaining unaffected information.  The instruction, reasoning, and selected
action provide context but are not new external evidence; null results and
failed actions are observations.

\paragraph{Belief-conditioned action assessment and selection.}
Conditioned on \(\widetilde b_t\), \textsc{AssessActions} produces a
natural-language assessment \(r_t\) that compares feasible actions according to
likely objective progress, the decision relevance of possible observations,
remaining task requirements, and execution cost.  The assessment explains which
action is preferred and why, linking anticipated outcomes to the current
evidence.  The comparison applies explicit qualitative criteria,
similar to rubric-based LLM assessment, rather than assigning scalar utilities
\citep{zheng2023judging,hashemi2024llmrubric}.  \textsc{SelectAction} then
chooses an action consistent with the ordering recorded in \(r_t\).  Termination
is assessed alongside the other actions.  If selected, the agent synthesizes a
response from the current belief without another environment interaction.

Algorithm~\ref{alg:implicit-bayesreact} summarizes the resulting control loop.
Appendix~\ref{app:implicit-operationalization} gives additional operational
details; benchmark-specific observation and action semantics remain outside the
method definition.

\begin{algorithm}[t]
\caption{Implicit BayesReAct}
\label{alg:implicit-bayesreact}
\begin{algorithmic}[1]
\Require task instruction $g$, environment $\mathcal E$
\State $t\gets0$, $H_0 \gets \emptyset$
\State $\widetilde b_0 \gets$ \Call{InitializeBelief}{$g,H_0$}
\Loop
    \State $r_t\gets$
        \Call{AssessActions}{$g,H_t,\widetilde b_t$}
    \State $a_t\gets$
        \Call{SelectAction}{$g,H_t,\widetilde b_t,r_t$}
    \If{$a_t$ terminates the task}
        \State \Return \Call{Synthesize}{$g,H_t,\widetilde b_t$}
    \EndIf
    \State $o_{t+1}\sim P_{\mathcal E}(\cdot\mid H_t,a_t)$
    \State $H_{t+1}\gets H_t\oplus(r_t,a_t,o_{t+1})$
    \State $\widetilde b_{t+1}\gets$
        \Call{UpdateBelief}{$\widetilde b_t,a_t,o_{t+1}$}
    \State $t\gets t+1$
\EndLoop
\end{algorithmic}
\end{algorithm}

\section{Experiments}

\begin{table*}[t]
\centering
\small
\resizebox{\textwidth}{!}{%
\begin{tabular}{lcccc}
\hline
& \multicolumn{2}{c}{Opus 4.8 judge}
& \multicolumn{2}{c}{Sonnet 5 judge} \\
Method or comparison
  & Insights $\uparrow$
  & Summary $\uparrow$
  & Insights $\uparrow$
  & Summary $\uparrow$ \\
\hline
\multicolumn{5}{l}{\textit{Method performance: mean [95\% CI]}} \\
AgentPoirot
  & $4.92\;[4.47,\ 5.37]$
  & $4.79\;[4.28,\ 5.30]$
  & $4.37\;[3.93,\ 4.82]$
  & $3.63\;[3.19,\ 4.08]$ \\
Open Deep Research
  & $6.11\;[5.76,\ 6.45]$
  & $5.62\;[5.17,\ 6.07]$
  & $5.38\;[5.04,\ 5.73]$
  & $4.64\;[4.18,\ 5.11]$ \\
ReAct
  & $5.14\;[4.71,\ 5.57]$
  & $5.27\;[4.79,\ 5.75]$
  & $4.53\;[4.11,\ 4.96]$
  & $4.37\;[3.93,\ 4.81]$ \\
BayesReAct
  & $\mathbf{6.29\;[5.94,\ 6.63]}$
  & $\mathbf{6.40\;[5.96,\ 6.83]}$
  & $\mathbf{5.60\;[5.23,\ 5.96]}$
  & $\mathbf{5.29\;[4.82,\ 5.76]}$ \\
\hline
\multicolumn{5}{l}{\textit{Paired differences: BayesReAct minus comparison system [95\% CI]}} \\
$-$ AgentPoirot
  & $+1.362\;[0.970,\ 1.775]$
  & $+1.610\;[1.150,\ 2.080]$
  & $+1.226\;[0.824,\ 1.648]$
  & $+1.660\;[1.240,\ 2.090]$ \\
$-$ Open Deep Research
  & $+0.179\;[-0.073,\ 0.431]$
  & $+0.780\;[0.460,\ 1.110]$
  & $+0.217\;[-0.032,\ 0.471]$
  & $+0.650\;[0.320,\ 0.980]$ \\
$-$ ReAct
  & $+1.146\;[0.817,\ 1.496]$
  & $+1.130\;[0.700,\ 1.580]$
  & $+1.067\;[0.736,\ 1.416]$
  & $+0.920\;[0.510,\ 1.360]$ \\
\hline
\end{tabular}
}
\caption{InsightBench results on 100 tasks with Claude Opus 4.8 generation.
The upper panel reports means under two independent judges; the lower panel
reports task-paired differences with percentile-bootstrap 95\% confidence
intervals. Scores are G-Eval points on a 0--10 scale; higher is better.}
\label{tab:insightbench-results}
\end{table*}

Our main evaluation uses two complementary public benchmarks.
InsightBench \citep{sahu2025insightbench} is our primary benchmark because its
goal-driven analysis of structured business data closely resembles our industrial
applications: agents formulate follow-up questions, extract insights, and
combine their findings into a coherent summary. DiscoveryWorld
\citep{jansen2024discoveryworld} tests generalization beyond data analytics
through scientific investigation in a stateful environment, where agents test
hypotheses and use observations to guide further action. Aggregate results from
industrial research experiments appear in Appendix~\ref{sec:amazon}. We also use
AR-Bench \citep{zhou2025active} as a diagnostic stress test of active reasoning
under incomplete information. Its different feedback settings help identify
the strengths and limitations of belief-guided reasoning; detailed results
appear in Appendix~\ref{app:arbench}.

\subsection{InsightBench}
\label{sec:experiments-insightbench}

\begin{table}[t]
\centering
\small
\setlength{\tabcolsep}{4.5pt}
\begin{tabular}{@{}lcccc@{}}
\hline
& \multicolumn{2}{c}{Opus 4.8}
& \multicolumn{2}{c}{Sonnet 5} \\
Condition
  & Ins. $\uparrow$ & Sum. $\uparrow$
  & Ins. $\uparrow$ & Sum. $\uparrow$ \\
\hline
BayesReAct
  & $\mathbf{6.29}$ & $\mathbf{6.40}$
  & $\mathbf{5.60}$ & $\mathbf{5.29}$ \\
\quad w/o belief update
  & $6.10$ & $6.03$ & $5.40$ & $4.90$ \\
\quad w/o action assessment
  & $6.23$ & $6.19$ & $5.52$ & $5.25$ \\
\hline
\end{tabular}
\caption{Mechanism ablations on the same 100 tasks and evaluation protocol.
Paired effects and task-level diagnostics are reported in
Appendix~\ref{app:insightbench-task-level}.}
\label{tab:insightbench-ablations}
\end{table}

\begin{table}[t]
\centering
\small
\setlength{\tabcolsep}{3.5pt}
\begin{tabular}{lccc}
\hline
Method
  & Mean time
  & P95 time
  & Cost/task \\
\hline
BayesReAct
  & $5.23$ min & $6.78$ min & $\$1.38$ \\
ReAct
  & $1.19$ min & $1.57$ min & $\$0.48$ \\
AgentPoirot
  & $6.24$ min & $7.41$ min & $\$1.35$ \\
Open Deep Research
  & $8.40$ min & $10.61$ min & $\$2.20$ \\
\hline
\end{tabular}
\caption{Per-task InsightBench generation efficiency. Runtime excludes
evaluation; token costs use Amazon Bedrock Claude Opus 4.8 input, output,
cache-write, and cache-read rates.}
\label{tab:insightbench-efficiency}
\end{table}

\paragraph{Experimental setup.}
InsightBench evaluates end-to-end analysis of tabular business data from a
high-level goal rather than the answer to a predefined question
\citep{sahu2025insightbench}. Its 100 tasks require a set of distinct insights
and an integrated summary from the supplied context and tables. We compare
BayesReAct with a ReAct controller instantiated through
ReCoMa\footnote{\href{https://github.com/allenai/recoma}{ReCoMa repository}.},
the benchmark-native AgentPoirot, and Open Deep Research
(ODR)\footnote{\href{https://github.com/langchain-ai/open_deep_research}{Open
Deep Research repository}.}, a strong open-source research agent. All
conditions use Claude Opus 4.8 for generation;
Appendix~\ref{app:insightbench-details} documents the setup.

\paragraph{Metrics.}
We follow InsightBench's semantic evaluation protocol
\citep{sahu2025insightbench}.  For insight-level evaluation, each reference
insight is compared with every predicted insight, its highest-scoring match is
retained, and these best-match scores are averaged across reference insights.
The generated summary is scored directly against its reference. Every frozen
output is evaluated independently by Opus 4.8 and Sonnet 5, and the two judges
are reported separately. We use task-level percentile-bootstrap 95\%
confidence intervals for method means and paired differences.
Appendix~\ref{app:insightbench-details} details matching and resampling.

\begin{table*}[t]
\centering
\small
\resizebox{\textwidth}{!}{%
\begin{tabular}{lcccc}
\hline
Method or comparison
  & Knowledge $\uparrow$
  & Procedural $\uparrow$
  & Completion (\%) $\uparrow$
  & Steps $\downarrow$ \\
\hline
\multicolumn{5}{l}{\textit{Method performance: mean [95\% CI]}} \\
ReAct
  & $0.6736\;[0.6125,\ 0.7333]$
  & $0.8553\;[0.8189,\ 0.8853]$
  & $71.7\;[65.8,\ 77.5]$
  & $371.0\;[321.7,\ 427.2]$ \\
Hypothesizer
  & $0.6528\;[0.5868,\ 0.7153]$
  & $0.9018\;[0.8583,\ 0.9343]$
  & $72.5\;[64.2,\ 80.0]$
  & $329.2\;[278.6,\ 388.1]$ \\
BayesReAct
  & $\mathbf{0.7667}\;[0.7000,\ 0.8236]$
  & $\mathbf{0.9145}\;[0.8838,\ 0.9392]$
  & $\mathbf{83.3}\;[77.5,\ 88.3]$
  & $\mathbf{78.1}\;[68.9,\ 87.5]$ \\
\hline
\multicolumn{5}{l}{\textit{Paired differences: BayesReAct minus baseline [95\% CI]}} \\
BayesReAct $-$ ReAct
  & $+0.0931\;[0.0292,\ 0.1563]$
  & $+0.0592\;[0.0364,\ 0.0814]$
  & $+11.7\;[6.7,\ 16.7]$
  & $-292.9\;[-348.0,\ -244.4]$ \\
BayesReAct $-$ Hypothesizer
  & $+0.1139\;[0.0542,\ 0.1708]$
  & $+0.0127\;[-0.0059,\ 0.0331]$
  & $+10.8\;[5.8,\ 15.8]$
  & $-251.1\;[-308.5,\ -201.5]$ \\
\hline
\end{tabular}
}
\caption{DiscoveryWorld Normal results over 120 episodes per method. The upper
panel reports means; the lower panel reports paired differences with
theme-stratified cluster-bootstrap 95\% confidence intervals. Completion
differences are percentage points, and fewer steps are better.}
\label{tab:discoveryworld-results}
\end{table*}

\paragraph{Results.}
Table~\ref{tab:insightbench-results} reports method means and paired
differences over matched task identifiers.  BayesReAct attains the highest
insight and summary scores under both judges. Its advantage over AgentPoirot
and ReAct is separated from zero on both metrics. Against ODR, only the summary
advantage is resolved.

Table~\ref{tab:insightbench-ablations} isolates the two BayesReAct mechanisms by
removing either the persistent belief update or the explicit action assessment
from the otherwise shared scaffold. Persistent belief update has the clearer
effect, particularly on summary quality under both judges. The estimated effects
of action assessment are positive on both metrics under both judges, but all
four paired confidence intervals include zero. These estimates describe marginal
contributions within the shared scaffold rather than an additive decomposition
of the BayesReAct--ReAct difference.

Table~\ref{tab:insightbench-efficiency} reports generation-time efficiency.
ReAct is the fastest and least expensive system. BayesReAct is slower and more
expensive than ReAct, but faster than AgentPoirot and ODR, with a token cost
comparable to AgentPoirot.

BayesReAct has the highest mean insight and summary scores across all three
tested generation models and both judges.
Appendix~\ref{app:insightbench-cross-model} reports the full results and
Appendix~\ref{app:insightbench-task-level} provides task-level diagnostics.
We include a detailed illustrative example in
Appendix~\ref{app:insightbench-cases} to demonstrate how BayesReAct's belief
updates help align its final recommendations with the available evidence.

\subsection{DiscoveryWorld}
\label{sec:experiments-discoveryworld}

\paragraph{Experimental setup.}
We use the text-only Normal setting of DiscoveryWorld
\citep{jansen2024discoveryworld} and compare BayesReAct with the benchmark's
ReAct and Hypothesizer agents over 120
episodes per method. All three use Claude Opus 4.8 for generation.
Appendix~\ref{app:discoveryworld-themes} details the task composition, limits,
and baseline integration.

\paragraph{Metrics.}
We report the official knowledge, procedural, and completion measures, together
with environment steps. Knowledge evaluates the agent's explanatory account;
procedural score records task-relevant actions and milestones; completion is
the terminal task outcome. We estimate paired differences with a
theme-stratified cluster bootstrap. Appendix~\ref{app:discoveryworld-themes}
details metric scaling and resampling.

\paragraph{Results.}
Table~\ref{tab:discoveryworld-results} shows that BayesReAct attains the
highest point estimate on all three official outcome measures while using
substantially fewer environment steps than either baseline.  Relative to
ReAct, the paired intervals exclude zero for knowledge, procedural score, and
completion.  Relative to Hypothesizer, the intervals exclude zero for
knowledge and completion, while the smaller procedural difference remains
uncertain.  The step reduction is separated from zero against both baselines.
BayesReAct also uses fewer steps on the matched subset of episodes completed
by all three methods.

Together with InsightBench (Section~\ref{sec:experiments-insightbench}), these results indicate that BayesReAct's gains are
not confined to open-ended analysis over structured data, but extend to
long-horizon, state-changing interaction. Theme-level and sensitivity analyses,
along with representative trajectories, appear in
Appendix~\ref{app:discoveryworld-themes}.

As an additional stress test, we use AR-Bench to probe the limits of this
transfer across three active-reasoning tasks \citep{zhou2025active}. In Guessing
Numbers, the agent identifies a hidden four-digit sequence from feedback on correct digits
and positions; in Situation Puzzles, it asks yes-or-no questions to reconstruct a
hidden causal explanation; and in Detective Cases, it interrogates suspects to
identify a murderer from potentially conflicting, source-dependent testimony.
BayesReAct achieves perfect accuracy with the fewest interaction rounds on
Guessing Numbers and the highest character-level F1 on Situation Puzzles,
although its word-level F1 ranks third. On Detective Cases, however, it
underperforms Tree of Thoughts. BayesReAct frequently selects a decoy instructed
to appear suspicious, suggesting difficulty distinguishing evidence of guilt
from deliberately suspicious behavior.
Full results, paired analyses, and contrasting trajectories appear in
Appendix~\ref{app:arbench}.

\section{Conclusion}
\label{sec:conclusion}

We proposed BayesReAct, an implicit-Bayesian extension of ReAct for sequential
decision-making when evidence accumulates and the relevant task state remains
uncertain. BayesReAct augments ReAct
with a persistent, evidence-linked qualitative belief state that is updated
after each observation, and with belief-conditioned action assessment before
selection. These mechanisms preserve the functional roles of Bayesian belief
update and decision-theoretic action selection through auditable, model-authored
proxies, without claiming calibrated posterior inference, numerical
expected-utility optimization, or Bayes-optimal control. Across internal and
public evaluations spanning diverse task settings, BayesReAct generally
improves analytical outcomes relative to the comparison agents, sometimes at
the cost of longer runtime and greater token use.

\clearpage
\section*{Limitations}
\label{sec:limitations}

The InsightBench ablations (Table~\ref{tab:insightbench-ablations}) provide
clearer support for persistent belief update, particularly in summary quality,
than for explicit action assessment, whose incremental benefit remains
uncertain. BayesReAct is also vulnerable to strategically misleading evidence:
in AR-Bench Detective Cases, it frequently treats behavior intended to arouse
suspicion as evidence of guilt (Appendix~\ref{app:arbench-cases}). On
InsightBench, the full system takes longer and costs more than the simpler
ReAct baseline (Table~\ref{tab:insightbench-efficiency}). This trade-off suits
the high-value, non-real-time tasks studied here; low-latency use requires
further evaluation.

Future work will study how confidence estimates for verifiable sub-tasks
can guide additional checks or human review. Agents often fail to act on unexpected but
useful observations \citep{englander2026agents}. We will test whether these
checks help agents correct mistaken beliefs and choose better actions. We will
also test when detailed action assessment improves decisions enough to justify
its computational cost.

\bibliography{custom}

\clearpage
\appendix
\raggedbottom
\renewcommand{\dbltopfraction}{0.85}
\renewcommand{\dblfloatpagefraction}{0.8}
\renewcommand{\textfraction}{0.1}

\section{Implicit BayesReAct Operationalization}
\label{app:implicit-operationalization}

Section~\ref{sec:3.2} states the two method-level proxies: qualitative belief
update and belief-conditioned action assessment.  This appendix describes how
our implementation makes those proxies persistent and consequential.  It is one
realization of BayesReAct rather than an additional theoretical assumption.
The LLM supplies the semantic content of beliefs and action comparisons; the
runtime enforces ordering, identity, provenance, and completion constraints.

\subsection{From normative roles to qualitative proxies}

Table~\ref{tab:proxy-correspondence} maps the objects in
Section~\ref{sec:3.1} to their operational counterparts.  The correspondence is
functional rather than numerical.  In particular, the implementation neither
constructs an enumerable hypothesis space nor estimates likelihoods, posterior
probabilities, or cardinal utilities.

\begin{table*}[tp]
\centering
\small
\setlength{\tabcolsep}{5pt}
\begin{tabular}{>{\raggedright\arraybackslash}p{0.18\textwidth}>{\raggedright\arraybackslash}p{0.34\textwidth}>{\raggedright\arraybackslash}p{0.40\textwidth}}
\toprule
Normative role & Qualitative proxy & Operational consequence \\
\midrule
Belief \(b_t\)
  & A versioned textual state containing hypotheses, uncertainty, objectives,
    findings, and evidence references.
  & The next action portfolio and the terminal response must cite the currently
    active belief version. \\
Belief update
  & A model-authored patch that interprets newly recorded observations and
    states what changed.
  & A pending observation blocks further substantive action until an update
    incorporates it. \\
Available actions \(\mathcal A_t\)
  & Adapter-declared actions, their input schemas and capabilities, together
    with termination and feasible composite actions.
  & The runtime rejects undeclared actions, stale targets, invalid dependencies,
    and mechanically incompatible execution. \\
Action comparison
  & An ordinal assessment of direct task progress, decision relevance, future
    options, cost, and adverse consequences, accompanied by outcome
    contingencies.
  & Assessment precedes selection and remains inspectable, but no scalar utility
    or numerical optimizer is introduced. \\
Termination
  & A stop decision tied to objective status, unresolved uncertainty, recorded
    evidence, and the environment's completion signal when applicable.
  & Ordinary finalization requires completed or evidence-grounded infeasible
    objectives; hard limits permit only an explicitly partial result. \\
\bottomrule
\end{tabular}
\caption{Correspondence between the normative formulation and the qualitative
operationalization.  The middle column contains model-authored semantic
judgments; the right column records mechanically enforceable consequences.}
\label{tab:proxy-correspondence}
\end{table*}

\subsection{Structured belief and evidence-conditioned update}

The active belief is a versioned, schema-validated record rather than an
unconstrained scratchpad.  Table~\ref{tab:belief-schema} groups its fields by
methodological purpose.  Stable identifiers preserve continuity across updates
and make changes to a hypothesis, objective, or finding distinguishable from
silent replacement.

\begin{table*}[tp]
\centering
\small
\setlength{\tabcolsep}{6pt}
\begin{tabular}{>{\raggedright\arraybackslash}p{0.22\textwidth}>{\raggedright\arraybackslash}p{0.70\textwidth}}
\toprule
Component & Operational content \\
\midrule
Hypotheses and uncertainty
  & Competing explanations, their qualitative status, supporting and
    counter-evidence, and the material uncertainty that remains. \\
Decision frontier
  & Unresolved questions whose answers could change a conclusion, action, or
    completion decision; primary questions are distinguished from supporting
    exploration. \\
Objective ledger
  & Visible task requirements, evidence-based acceptance conditions, and their
    current status, preventing required work from disappearing across turns. \\
Candidate findings
  & Atomic claims under development.  A finding can be marked supported only
    when it cites recorded observations. \\
Evidence provenance
  & References linking belief-level judgments, hypotheses, findings, objectives,
    and action reassessments to the observations on which they depend. \\
Update record
  & A concise account of what changed, including how failed, null, or
    disconfirming actions alter uncertainty or action priority. \\
\bottomrule
\end{tabular}
\caption{Method-level organization of the structured belief proxy.  The
implementation stores these components in a versioned record; their semantic
content is generated and updated by the LLM.}
\label{tab:belief-schema}
\end{table*}

The initial update creates at least one hypothesis, one primary frontier item,
one required objective, and one required candidate finding.  Later updates are
patches: changed records replace earlier versions with the same identifier,
while unmentioned records remain active.  A required objective cannot disappear
or be downgraded.  Marking it infeasible requires recorded attempts, blocking
evidence, and an account of the remaining paths considered.

Every completed or recoverably failed environment action yields an immutable
observation.  The next belief patch must cite all observations produced since
the preceding update, including null results and recoverable failures.  It may
strengthen or weaken hypotheses, resolve frontier items, revise objective
status, support findings, or change the priority of later actions.  If an
action failed or produced no material result, the patch also records how that
outcome changes the action's assessment.  The runtime verifies the existence
and continuity of these references, but the LLM remains responsible for
interpreting what the evidence means.

Once accepted, the patch produces a new active belief version.  This version is
the only state that may authorize the next action or final response.  An action
proposal tied to an earlier version is rejected, as is any attempt to act while
an observation remains uninterpreted.  These constraints make the belief part
of the control path rather than optional explanatory prose.

\begin{figure*}[tp]
\refstepcounter{prompt}
\label{prompt:core-instruction}
\textbf{Prompt~\theprompt: BayesReAct core instruction template.}
\par\smallskip
\small
\setlength{\tabcolsep}{5pt}
\renewcommand{\arraystretch}{1.05}
\begin{tabular}{@{}>{\bfseries\raggedright\arraybackslash}p{0.15\textwidth}>{\raggedright\arraybackslash}p{\dimexpr0.85\textwidth-10pt\relax}@{}}
\toprule
\multicolumn{2}{@{}l@{}}{\textbf{System instruction}} \\
\multicolumn{2}{@{}>{\raggedright\arraybackslash}p{\textwidth}@{}}{The mathematics is a normative reference model.  Perform qualitative,
evidence-conditioned belief update and action assessment rather than
inventing calibrated probabilities or claiming exact Bayesian optimization.} \\
\midrule
\multicolumn{2}{@{}l@{}}{\textbf{A. Belief update}} \\[3pt]
Inputs & \promptvar{ACTIVE BELIEF}, \promptvar{NEW OBSERVATION}, and
\promptvar{TASK OBJECTIVES}. \\[4pt]
Instruction & Update a compact belief containing competing hypotheses, material uncertainty,
unresolved decision-relevant questions, objective status, candidate findings,
and evidence references.  Interpret every material observation before another
substantive action is taken.  Null, failed, invalid, and disconfirming outcomes
remain evidence when they affect uncertainty or action priority.  Update the
active state rather than silently replacing it with an unrelated plan. \\[4pt]
Return & an evidence-linked belief patch that states what changed, what remains
uncertain, and which objectives are still unresolved. \\
\midrule
\multicolumn{2}{@{}l@{}}{\textbf{B. Belief-conditioned action assessment}} \\[3pt]
Inputs & \promptvar{UPDATED BELIEF}, \promptvar{FEASIBLE ACTIONS}, and
\promptvar{REMAINING OBJECTIVES}. \\[4pt]
Reasoning & Compare feasible actions under the updated belief.  Consider whether each
action directly advances a required objective, whether its possible observation
could change a conclusion or subsequent action, and what cost or adverse
consequence it entails.  Do not equate zero information gain with zero task
value.  Record the resulting ordinal comparison as the action-assessment
reasoning trace. \\[4pt]
Selection & Only after completing that comparison, select an action consistent with it.
Returning the answer is also an action; select it only when its claims are
grounded in recorded observations and required objectives are resolved, or
when a hard control limit requires an explicitly partial result. \\[4pt]
Return & the action-assessment reasoning trace and, separately, the selected next action;
if the selected action terminates the task, return a grounded final or
explicitly partial response that preserves material unresolved uncertainty. \\
\bottomrule
\end{tabular}
\par\smallskip
\noindent Blocks A and B correspond to belief update and belief-conditioned
action assessment in Section~\ref{sec:3.2}.  Implementation-only validation and
transport instructions are omitted.
\end{figure*}

\subsection{Action assessment, selection, and portfolios}

The adapter exposes the actions available in an environment, their argument
schemas, and mechanical capabilities such as whether an action is read-only,
state-changing, reversible, or safe to run in parallel.  These declarations
specify feasibility, not strategy.  The LLM decides which actions are useful
under the active belief.

For each proposed action, the model records the objective or open frontier it
addresses, a qualitative assessment, and at least one plausible outcome
contingency.  The assessment considers direct progress toward a required
objective, whether a possible observation could change a conclusion or later
action, future options, execution cost, and adverse consequences.  These
criteria form an ordinal rubric.  They are not converted into commensurate
scores or summed numerically.  This distinction matters when an action has
little information value but is still necessary for completion, such as
waiting for an environment transition, carrying out a required operation, or
verifying that a state change occurred.

Assessment and selection are represented separately.  The reasoning trace
records the comparison, after which the model selects an action consistent with
that comparison.  The runtime can validate that the proposal cites the active
belief, uses declared actions, and targets live records.  It does not determine
which domain action is semantically best.  This division preserves the sequence
specified in Section~\ref{sec:3.2} without claiming that Python computes an
action value.

A proposal may contain one action or a portfolio bound to the same belief
version.  Each member retains its own rationale, targets, contingencies, and
qualitative assessment; the portfolio also records dependencies and a joint
rationale.  The model may therefore express complementarity or redundancy
without assuming that portfolio value is additive.  Execution remains
capability-aware.  Independent actions run together only when the adapter marks
them safe for parallel execution.  Otherwise the runtime executes one ready
action and defers the rest for reassessment after the resulting observation.
State-changing actions are therefore normally interleaved with belief updates,
whereas compatible read-only analyses may be interpreted jointly in the next
patch.

Mechanically equivalent actions cannot be placed in the same portfolio.  A
later repeat must identify the earlier action and cite a belief-level
reassessment explaining why new evidence, a changed environment state, or
elapsed time makes the repeat useful.  This rule does not forbid repetition;
it prevents an ineffective action from being repeated without a corresponding
change in the agent's information state or task state.

\subsection{Completion and evidence-grounded synthesis}

Termination is assessed with the other available actions.  The objective ledger
prevents low information value from being mistaken for task completion.  An
ordinary terminal response is accepted only when every required objective is
satisfied or has an evidence-grounded infeasible disposition, all pending
observations have been incorporated, and the answer cites evidence present in
the active belief.
Supported required findings must appear in the final claims, while open
frontier items remain visible as uncertainty.

Some environments provide an authoritative completion signal.  In that case,
the agent cannot infer successful completion solely from its own belief; the
public environment state must also be terminal.  For evidence-based analytical
tasks, objective acceptance conditions and recorded evidence provide the
completion authority.  Hard action, tool, or elapsed-time limits are handled
separately.  They can place the session in a finalization-only state, but the
model cannot create that state by assertion.  A forced response must identify
each unresolved required objective, the best remaining action class, its
plausible outcomes, and the uncertainty left by the interruption.

These checks establish evidence closure from observation to belief, finding,
and final claim.  They validate reference identity and state continuity, not
whether an observation semantically proves a claim.  That judgment remains
model-authored and is evaluated at the task level.

\begin{table*}[tp]
\centering
\small
\setlength{\tabcolsep}{5pt}
\begin{tabular}{@{}>{\raggedright\arraybackslash}p{0.25\textwidth}>{\raggedright\arraybackslash}p{0.32\textwidth}>{\raggedright\arraybackslash}p{0.29\textwidth}>{\raggedright\arraybackslash}p{0.07\textwidth}@{}}
\toprule
Evidence received & Recorded belief update & Next assessment or action & State \\
\midrule
No data examined yet.
 & Category composition and workflow-related delays remain competing explanations.
 & Inspect the fields and establish category and department comparisons.
 & 0001 \\[4pt]
Cost Reduction goals have long date spans in every department; they account
for 108 of Finance's 214 goals.
 & The Finance-specific explanation weakens. The belief attributes its high
 department average to category composition; the workflow explanation remains open.
 & Compare states, priorities, and completion percentages within Cost Reduction.
 & 0003 \\[4pt]
Long spans persist among completed goals and across priorities; completion
percentages are similar across categories.
 & The workflow-stall hypothesis, H2, changes from live to rejected,
 citing these comparisons as counterevidence.
 & Examine start-quarter trends, ownership, and description text rather than
 repeat the workflow checks.
 & 0004 \\[4pt]
Cost Reduction spans rise across successive start quarters; no single owner
accounts for the Finance pattern.
 & Add the temporal pattern as a supported finding while retaining the
 rejected hypothesis and its counterevidence.
 & Integrate the category, composition, and temporal findings into the answer.
 & 0005 \\
\bottomrule
\end{tabular}
\caption{Four of the five belief snapshots from the final \texttt{flag-032}
run, abridged and paraphrased. State numbers identify the recorded snapshots.
The example shows how the agent retains counterevidence while selecting
analyses for the questions that remain open.}
\label{tab:belief-transition-example}
\end{table*}

\subsection{Core prompt and tool contract}

Prompt~\ref{prompt:core-instruction} reproduces the canonical method-level
instruction template supplied to the LLM.  Angle-bracketed monospace fields
denote runtime content rather than literal fixed text.  Software-specific
field names, recovery messages, and budget bookkeeping are omitted; the complete
frozen prompt and machine-readable schemas accompany the implementation.

\subsection{A recorded belief transition}
\label{app:recorded-belief-transition}

Table~\ref{tab:belief-transition-example} follows the recorded belief in
InsightBench task \texttt{flag-032}, which asks why Finance's Cost Reduction
goals have long durations. The agent initially retains both category
composition and workflow-related explanations. Comparisons across departments,
states, and priorities change which explanations it retains and which
questions it pursues. Here, duration means the planned span between start and
end dates, not observed time spent completing a goal.
Appendix~\ref{app:insightbench-cases} compares the resulting findings with
those of the baselines.

\FloatBarrier
\section{Additional InsightBench Results}
\label{app:insightbench}

\begin{table*}[tp]
\centering
\small
\setlength{\tabcolsep}{4pt}
\begin{tabular}{lcccc}
\toprule
Method
  & \multicolumn{2}{c}{Opus 4.8 judge}
  & \multicolumn{2}{c}{Sonnet 5 judge} \\
  & Insights $\uparrow$ & Summary $\uparrow$
  & Insights $\uparrow$ & Summary $\uparrow$ \\
\midrule
\multicolumn{5}{l}{\textbf{Generation: Sonnet 4.6}} \\[2pt]
AgentPoirot & $4.87$ & $4.38$ & $4.42$ & $3.30$ \\
Open Deep Research & $5.34$ & $5.25$ & $4.65$ & $4.44$ \\
ReAct & $3.65$ & $3.16$ & $3.05$ & $2.56$ \\
BayesReAct & $\mathbf{6.24}$ & $\mathbf{6.14}$
  & $\mathbf{5.38}$ & $\mathbf{4.85}$ \\
\textit{$\Delta$ over strongest}
  & $+0.90\;[0.60,\ 1.22]$ & $+0.89\;[0.47,\ 1.31]$
  & $+0.72\;[0.44,\ 1.02]$ & $+0.41\;[0.05,\ 0.77]$ \\
\midrule
\multicolumn{5}{l}{\textbf{Generation: Haiku 4.5}} \\[2pt]
AgentPoirot & $4.39$ & $3.82$ & $3.98$ & $2.93$ \\
Open Deep Research & $4.60$ & $4.23$ & $3.90$ & $3.30$ \\
ReAct & $4.07$ & $3.80$ & $3.57$ & $2.92$ \\
BayesReAct & $\mathbf{4.99}$ & $\mathbf{4.63}$
  & $\mathbf{4.33}$ & $\mathbf{3.80}$ \\
\textit{$\Delta$ over strongest}
  & $+0.39\;[-0.04,\ 0.83]$ & $+0.40\;[-0.12,\ 0.93]$
  & $+0.34\;[0.01,\ 0.70]$ & $+0.50\;[0.02,\ 0.99]$ \\
\bottomrule
\end{tabular}
\caption{InsightBench cross-model results over all 100 tasks.  Within each
generation-model block, all methods use the same generator and the two judges
independently score the same frozen outputs.  Bold denotes the best method in
each block and column.  The \textit{$\Delta$ over strongest} row reports
BayesReAct minus the comparison system with the highest mean in that column,
with a paired percentile-bootstrap 95\% confidence interval over the same 100
task identifiers; that system is Open Deep Research in every column except
Haiku 4.5 insights under the Sonnet 5 judge, where it is AgentPoirot.  All
values use the same 0--10 G-Eval-point scale as
Table~\ref{tab:insightbench-results}.}
\label{tab:insightbench-cross-model}
\end{table*}

\subsection{Experimental and evaluation details}
\label{app:insightbench-details}

ReAct is instantiated through the pinned ReCoMa implementation. AgentPoirot
uses the benchmark-native implementation, and ODR uses the released
open-source research workflow. Each system retains its native control loop. The
harness provides AWS Bedrock access, benchmark isolation, and artifact
conversion; ODR's web search is disabled so that it can use only the supplied
tables. These are therefore system-level benchmark comparisons rather than
runtime-matched interventions.

The two ablations preserve the task, generation model, data interface, and
output and evaluation contracts. The \emph{w/o belief update} condition removes
the persistent belief ledger and its update operation while retaining explicit
qualitative action comparison. The \emph{w/o action assessment} condition
retains the ledger and observation-conditioned updates but removes explicit
candidate-action assessment. All six conditions use Claude Opus 4.8 through
AWS Bedrock and cover the full 100-task set. Gold insights and evaluator
instructions are unavailable during generation, evaluation consumes only
sealed predictions, and generation failures are retained as deterministic
zeros.

The G-Eval-style evaluator assigns ratings from 1 to 10. For the insight metric,
each reference insight is compared with every prediction and only its
highest-scoring match is retained; these scores are averaged over reference
insights. The summary is rated directly against its reference. Opus 4.8 and
Sonnet 5 evaluate the same frozen artifacts with the same prompt and matching
rule, and their scores are not ensembled. Thus, the two judges test evaluator
sensitivity within the Claude model family rather than provide independent
replicates.

For paired comparisons, we compute full-minus-comparator differences on
matched task identifiers and resample the 100 identifiers with replacement.
The same task-level scheme produces the method-mean intervals in
Table~\ref{tab:insightbench-results}. We use one million percentile-bootstrap
replicates. The intervals capture between-task
sampling uncertainty conditional on the frozen predictions and judge outputs;
they do not include repeated-judge sampling uncertainty.

\begin{figure*}[tp]
\centering
\includegraphics[width=\textwidth]{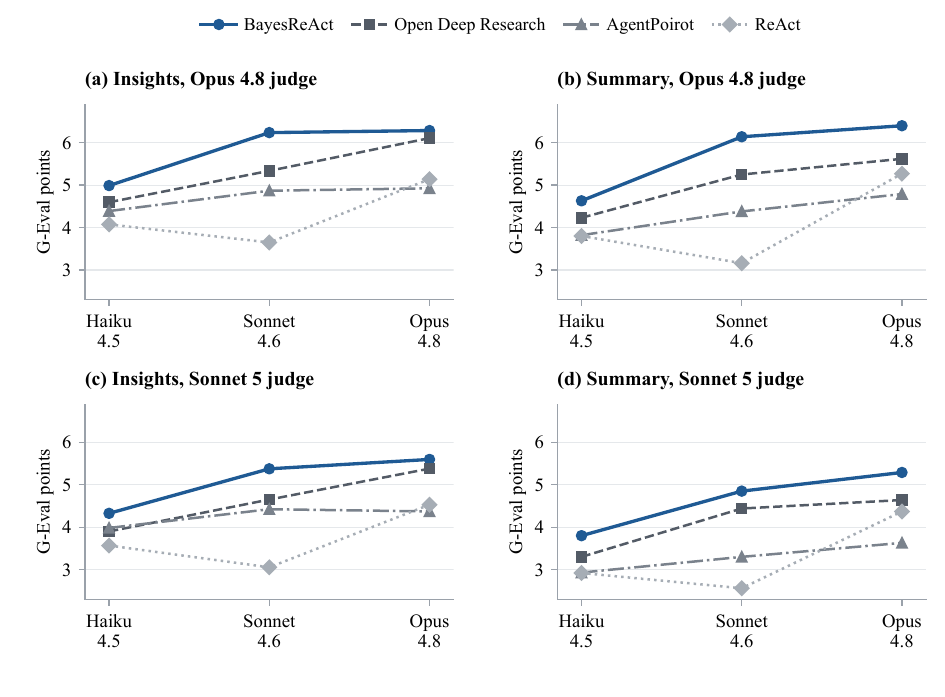}
\caption{InsightBench scores across the three generation models, ordered by
increasing generator capability, for both metrics and both judges.  Each point
is the mean over the same 100 tasks, on the same 0--10 G-Eval-point scale as
Table~\ref{tab:insightbench-results}.  The Opus 4.8 column repeats the main-text
experiment so that all three generators can be read on one axis.}
\label{fig:insightbench-crossmodel}
\end{figure*}

\begin{figure*}[tp]
\centering
\includegraphics[width=\textwidth]{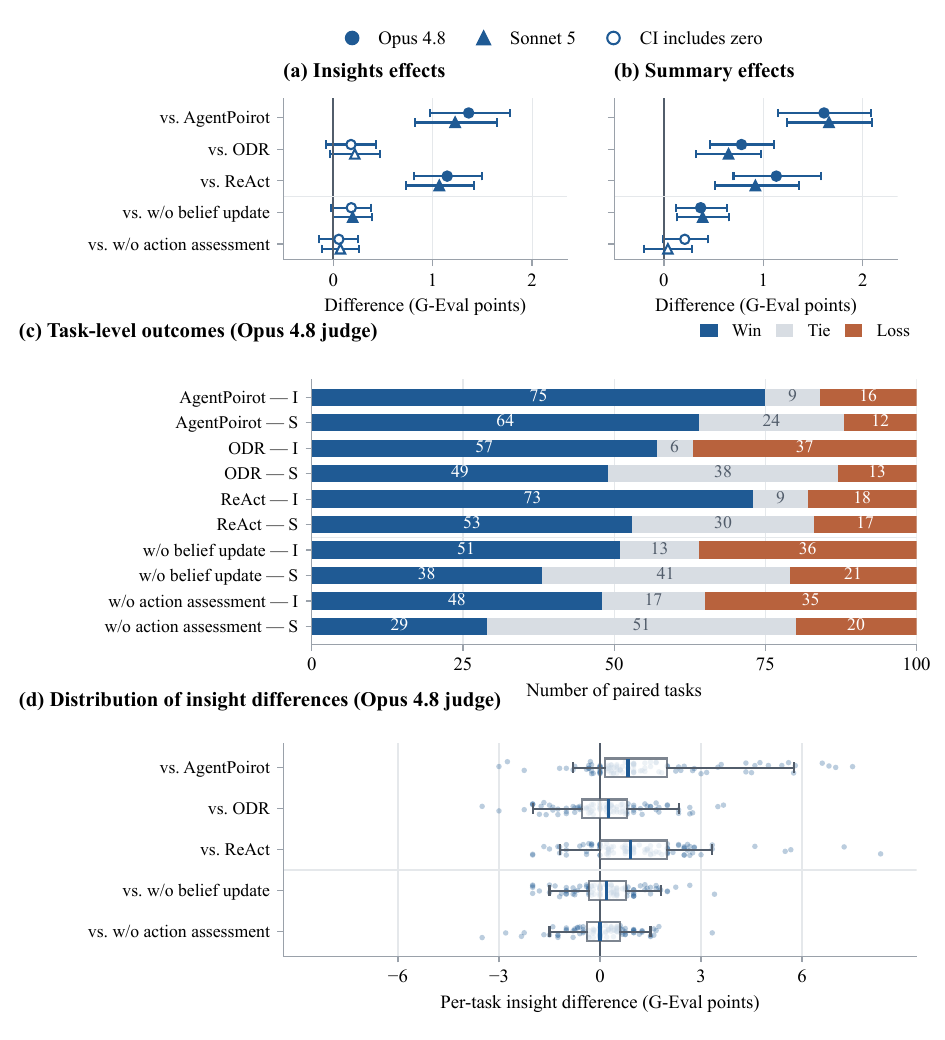}
\caption{Task-level InsightBench diagnostics over the same 100 tasks per
comparison.  (a)--(b) Paired effects with 95\% confidence intervals under both
judges; filled markers denote intervals that exclude zero and hollow markers
those that include it.  (c) Task-level win/tie/loss balance under the Opus 4.8
judge; I and S denote Insights and Summary.  (d) Distribution of per-task insight differences under the same judge,
with boxes spanning the interquartile range and whiskers the 5th to 95th
percentiles.  In each panel the horizontal rule separates external comparison
systems from within-scaffold ablations.  Blue favors BayesReAct, orange favors
the comparator, and gray denotes ties.}
\label{fig:insightbench-overview}
\end{figure*}

\begin{table*}[tp]
\centering
\small
\setlength{\tabcolsep}{5pt}
\begin{tabular}{@{}>{\raggedright\arraybackslash}p{0.14\textwidth}>{\raggedright\arraybackslash}p{0.37\textwidth}>{\raggedright\arraybackslash}p{0.44\textwidth}@{}}
\toprule
Finding & BayesReAct & Matched baseline findings \\
\midrule
\multicolumn{3}{@{}l}{\textbf{\texttt{flag-032}: Why do Finance's Cost Reduction goals have long date spans?}} \\[3pt]
Composition
 & Cost Reduction accounts for 108/214 Finance goals. Its long spans across
 departments explain Finance's high aggregate mean.
 & ReAct, AgentPoirot, and ODR also identify the category-wide pattern;
 this finding is shared rather than unique to BayesReAct. \\[4pt]
Temporal change
 & Mean spans within Cost Reduction rise from 186.6 to 245.0, 298.4, and
 354.4 days across the four 2022 start quarters.
 & ReAct reports temporal stability within Finance Cost Reduction, extending
 its window into 2023. All start dates are in 2022; the corresponding
 quarterly means are 184.4, 248.1, 297.3, and 354.1 days. \\
\midrule
\multicolumn{3}{@{}l}{\textbf{\texttt{flag-049}: Is incident assignment placing uneven strain on agents?}} \\[3pt]
Assignment counts
 & All five assignees have exactly 100 incidents. The answer rejects raw-count
 imbalance and distinguishes it from modest differences in priority mix.
 & All three baselines also recover the equal counts. The important
 disagreement concerns whether duration can support further workload claims. \\[4pt]
Duration validity
 & Closing dates precede opening dates in 264/500 records. The answer
 excludes uncorrected duration as a reliable measure of workload strain.
 & ReAct reports 107 invalid records but still recommends redistribution
 using duration rankings. AgentPoirot acknowledges the defect but retains
 duration-based recommendations. ODR reports that runtime restrictions
 prevented its time analysis. \\
\bottomrule
\end{tabular}

\medskip
\begin{tabular}{lcccc}
\toprule
 & \multicolumn{2}{c}{\texttt{flag-032}} & \multicolumn{2}{c}{\texttt{flag-049}} \\
Method & Opus: I / S & Sonnet: I / S & Opus: I / S & Sonnet: I / S \\
\midrule
ReAct       & 4.67 / 4 & 4.17 / 3 & 6.00 / 3 & 4.50 / 3 \\
AgentPoirot & 4.83 / 4 & 3.83 / 3 & 5.50 / 7 & 5.00 / 3 \\
ODR         & 5.67 / 4 & 4.83 / 3 & 5.50 / 4 & 5.00 / 3 \\
BayesReAct  & \textbf{8.00 / 8} & \textbf{7.67 / 7}
            & \textbf{9.00 / 9} & \textbf{9.00 / 8} \\
\bottomrule
\end{tabular}
\caption{Same-task InsightBench comparisons, abridged from archived final
answers and checked against the supplied data. I / S denotes Insights /
Summary on the 1--10 scale, evaluated by Opus 4.8 and Sonnet 5. All four
methods use Opus 4.8 for generation. Date spans in \texttt{flag-032} are
planned intervals, not measured execution times. The corresponding
BayesReAct belief transitions appear in
Table~\ref{tab:belief-transition-example}.}
\label{tab:insightbench-cases}
\end{table*}

\subsection{Cross-Model Results}
\label{app:insightbench-cross-model}

Table~\ref{tab:insightbench-cross-model} repeats the four system-level
comparisons with two additional generation models.  Each method is run on all
100 InsightBench tasks with either Sonnet 4.6 or Haiku 4.5, and each frozen
output is evaluated independently by Opus 4.8 and Sonnet 5.  The two mechanism
ablations remain confined to the main Opus 4.8 experiment in
Table~\ref{tab:insightbench-ablations}.

BayesReAct's advantage does not depend on the largest generation model
(Figure~\ref{fig:insightbench-crossmodel}). With Sonnet 4.6, its insight scores
are close to those obtained with Opus 4.8. The paired intervals for its
advantage over the strongest baseline exclude zero on both metrics under both
judges. With Haiku 4.5,
BayesReAct still leads on all point estimates, but the paired intervals exclude
zero only under the Sonnet 5 judge. The baselines do not improve uniformly
with generator capability: ReAct, for example, scores lowest with Sonnet 4.6.

For one Haiku 4.5 BayesReAct task,
one of the candidate--reference insight pairs triggered both judges' content
filter.  A meaning-preserving rewrite of only the trigger phrase received the
minimum rating from both judges and did not change the best match for that
reference insight; all other pair scores use the original output.

\subsection{Task-Level Diagnostics}
\label{app:insightbench-task-level}

Figure~\ref{fig:insightbench-overview} reports paired effects and shows how
their direction and magnitude vary across tasks, complementing the aggregate
results in Tables~\ref{tab:insightbench-results}
and~\ref{tab:insightbench-ablations}.

The tie counts also make the granularity of each metric visible.  The insight
score averages best matches over several reference insights and therefore
rarely produces exact ties, whereas the summary score is a single rating and
ties are common.  This limits how sharply small summary differences can be
resolved, and it is one reason the isolated action-assessment effect is
estimated less precisely than its consistently positive direction suggests.

\subsection{Matched-task case studies}
\label{app:insightbench-cases}

Table~\ref{tab:insightbench-cases} compares final answers on two tasks with
the same input supplied to all four methods. The first concerns long planned
goal durations; the second asks about imbalance in incident assignments.
These cases show how the methods differ in the findings they retain and the
recommendations they draw from them.

In \texttt{flag-032}, rejecting a Finance-specific explanation does not end
the analysis: the subsequent temporal comparison adds a distinct finding.
In \texttt{flag-049}, BayesReAct reports equal assignment counts but rejects
duration-based workload claims because the timestamps are inconsistent.

\paragraph{A counterexample: overstating a trend.}
Task \texttt{flag-050} uses the same incident data as \texttt{flag-049} but
asks about increasing volume and its implications for workload. BayesReAct
reports a ``clear increasing trend across 2023,'' emphasizing February's
trough and October's peak. Yet the monthly sequence
is 41, 31, 33, 32, 36, 41, 42, 42, 48, 52, 38, 30, and 34, from January
2023 to January 2024. The numbers are real, but the headline overstates a
rise that reverses late in the year. ReAct describes this as a mid-year hump.
BayesReAct's summary receives 2 from Opus and 1 from Sonnet. BayesReAct
follows the question's increasing-volume premise despite the late-year decline.

\FloatBarrier
\section{DiscoveryWorld: Detailed Results and Analysis}
\label{app:discoveryworld-themes}

\begin{table*}[tp]
\centering
\small
\setlength{\tabcolsep}{5pt}
\begin{tabular}{@{}>{\raggedright\arraybackslash}p{31mm}lrrrr@{}}
\toprule
Theme & Method
  & Knowledge $\uparrow$
  & Procedural $\uparrow$
  & Done (\%) $\uparrow$
  & Steps $\downarrow$ \\
\midrule
Archaeology Dating
  & ReAct & \textbf{1.0000} & \textbf{1.0000} & \textbf{100.0} & 27.6 \\
  & Hypothesizer & \textbf{1.0000} & 0.9733 & \textbf{100.0} & 32.3 \\
  & BayesReAct & \textbf{1.0000} & \textbf{1.0000} & \textbf{100.0} & \textbf{24.9} \\
\midrule
Combinatorial Chemistry
  & ReAct & \textbf{0.8667} & \textbf{1.0000} & \textbf{100.0} & 196.5 \\
  & Hypothesizer & \textbf{0.8667} & 0.9889 & \textbf{100.0} & \textbf{93.3} \\
  & BayesReAct & 0.7333 & 0.9889 & 93.3 & 111.9 \\
\midrule
It's (not) Rocket Science!
  & ReAct & \textbf{0.9333} & 0.9619 & 80.0 & 352.4 \\
  & Hypothesizer & 0.7000 & 0.8857 & 53.3 & 139.2 \\
  & BayesReAct & 0.8667 & \textbf{1.0000} & \textbf{100.0} & \textbf{40.1} \\
\midrule
Lost in Translation
  & ReAct & 0.3667 & 0.7333 & 66.7 & 303.6 \\
  & Hypothesizer & 0.4333 & 0.8400 & 80.0 & 265.0 \\
  & BayesReAct & \textbf{0.5333} & \textbf{0.8933} & \textbf{86.7} & \textbf{45.1} \\
\midrule
Plant Nutrients
  & ReAct & 0.4667 & 0.9778 & 86.7 & 391.5 \\
  & Hypothesizer & 0.2000 & 0.9407 & 73.3 & 395.5 \\
  & BayesReAct & \textbf{1.0000} & \textbf{1.0000} & \textbf{100.0} & \textbf{49.3} \\
\midrule
Proteomics
  & ReAct & \textbf{1.0000} & \textbf{1.0000} & \textbf{100.0} & 26.8 \\
  & Hypothesizer & \textbf{1.0000} & \textbf{1.0000} & \textbf{100.0} & 35.9 \\
  & BayesReAct & \textbf{1.0000} & \textbf{1.0000} & \textbf{100.0} & \textbf{26.7} \\
\midrule
Reactor Lab
  & ReAct & 0.5333 & 0.7520 & 40.0 & 768.3 \\
  & Hypothesizer & 0.6667 & 0.8507 & 66.7 & 699.7 \\
  & BayesReAct & \textbf{0.8000} & \textbf{0.8880} & \textbf{80.0} & \textbf{103.2} \\
\midrule
Space Sick
  & ReAct & 0.2222 & 0.4175 & 0.0 & 901.3 \\
  & Hypothesizer & \textbf{0.3556} & \textbf{0.7351} & \textbf{6.7} & 972.6 \\
  & BayesReAct & 0.2000 & 0.5456 & \textbf{6.7} & \textbf{223.9} \\
\midrule
\textbf{Overall}
  & ReAct & 0.6736 & 0.8553 & 71.7 & 371.0 \\
  & Hypothesizer & 0.6528 & 0.9018 & 72.5 & 329.2 \\
  & BayesReAct & \textbf{0.7667} & \textbf{0.9145} & \textbf{83.3} & \textbf{78.1} \\
\bottomrule
\end{tabular}
\caption{DiscoveryWorld Normal results by theme and overall. Each theme-level
row averages 15 episodes (five seeds, three repeats per seed); Overall averages
all 120 episodes per method. Completion is reported as a percentage, and steps
are DiscoveryWorld environment steps.}
\label{tab:discoveryworld-theme-results}
\end{table*}

\subsection{Experimental and statistical details}

The text-only Normal setting contains eight discovery themes and five
parametric seeds per theme. Each of the resulting 40
$(\text{theme},\text{seed})$ instances is run three times, yielding 120
episodes per method. BayesReAct, ReAct, and Hypothesizer use Claude Opus 4.8
through AWS Bedrock for generation, the same model for knowledge evaluation,
and a nominal limit of 1,000 environment steps.\footnote{Four Hypothesizer
episodes recorded 1,010 steps; we retain the logged counts.} Each method
retains its native control loop and runtime.

Knowledge and procedural scores are scaled to $[0,1]$, completion is reported
as a percentage, and steps count environment interactions. We estimate
uncertainty with a paired, theme-stratified cluster percentile bootstrap. The
40 $(\text{theme},\text{seed})$ instances are the sampling units; all three
repeats within an instance remain together, and the same sampled instances are
used for each method. Each of one million bootstrap replicates samples five
instances within each fixed theme.

As a sensitivity analysis, we also resample all 40 instances without preserving
theme composition. The inferential pattern is unchanged: all three outcome
differences against ReAct remain positive, while against Hypothesizer the
knowledge and completion differences remain positive and the procedural
interval includes zero.

\begin{figure*}[t]
\centering
\includegraphics[width=\textwidth]{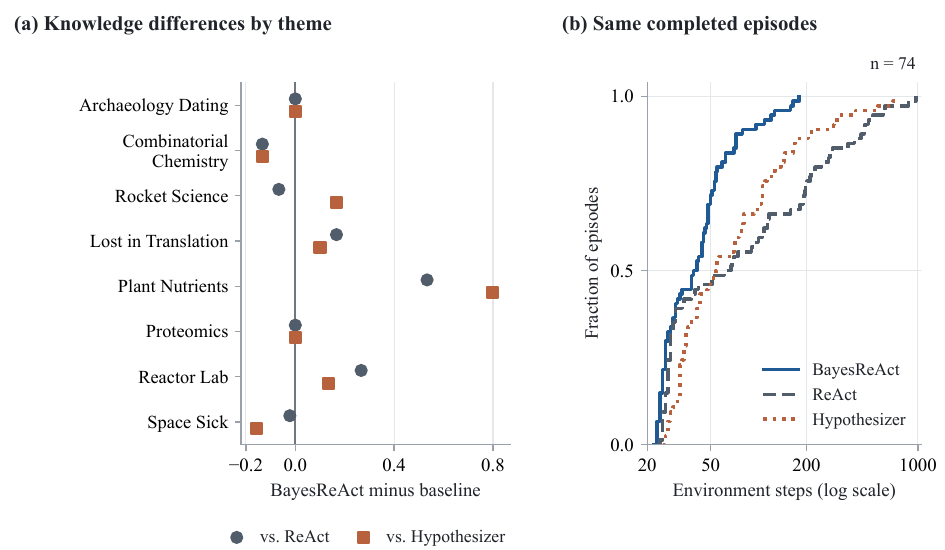}
\caption{DiscoveryWorld diagnostics. (a) Mean knowledge differences between
BayesReAct and each baseline on all 15 episodes per theme; positive values
favor BayesReAct. (b) Empirical step distributions on the same 74 episodes
completed by all three methods. The horizontal axis is logarithmic and includes
the full range of these matched episodes; this conditional comparison does not
replace the all-episode results in Table~\ref{tab:discoveryworld-theme-results}.}
\label{fig:discoveryworld-diagnostics}
\end{figure*}

\subsection{Theme-level results}

Table~\ref{tab:discoveryworld-theme-results} separates the aggregate result
into eight themes; Figure~\ref{fig:discoveryworld-diagnostics}a shows the
knowledge differences. Table~\ref{tab:discoveryworld-results} reports aggregate
uncertainty. Bold marks the best result within each theme, with ties retained.

The gains are concentrated in Plant Nutrients, Reactor Lab, and Lost in
Translation, where better explanatory knowledge accompanies more frequent
task completion. Archaeology Dating and Proteomics offer little room to
distinguish the methods: all three reach the ceiling on knowledge and
completion.

Successful execution does not always imply a better explanation. In Rocket
Science and Combinatorial Chemistry, BayesReAct completes all or nearly all
episodes without leading on knowledge. Space Sick remains difficult for all
three methods, with rare completion and low knowledge scores; Hypothesizer
performs best on knowledge and procedural scores.

\begin{table*}[tp]
\centering
\small
\setlength{\tabcolsep}{9pt}
\begin{tabular}{lrrrrrr}
\toprule
 & \multicolumn{3}{c}{Task completed} & \multicolumn{3}{c}{Task not completed} \\
\cmidrule(lr){2-4}\cmidrule(lr){5-7}
Method & Full K & Partial K & Zero K & Full K & Partial K & Zero K \\
\midrule
ReAct & 68 & 10 & 8 & 4 & 9 & 21 \\
Hypothesizer & 62 & 14 & 11 & 3 & 15 & 15 \\
BayesReAct & 79 & 16 & 5 & 0 & 7 & 13 \\
\bottomrule
\end{tabular}
\caption{Joint knowledge and completion outcomes on all 120 DiscoveryWorld
episodes per method. Full, partial, and zero knowledge denote $K=1$,
$0<K<1$, and $K=0$, respectively. Each row sums to 120.}
\label{tab:discoveryworld-joint}
\end{table*}

\subsection{Knowledge and task completion}

An agent can satisfy the task objective without recovering the explanatory
knowledge tested by the evaluator. Table~\ref{tab:discoveryworld-joint}
separates these outcomes. BayesReAct most often combines completion with full
knowledge, but each method also completes some episodes without recovering
any tested knowledge. Conversely, ReAct and Hypothesizer sometimes recover
full knowledge without completing the task. Explaining a rule and carrying
out the required work are distinct achievements.

\begin{figure*}[t]
\centering
\begin{minipage}[t]{0.485\textwidth}
\vspace{0pt}
\begin{tcolorbox}[colback=BayesPromptLight,colframe=BayesPromptRule,
  boxrule=0.5pt,arc=1mm,left=7pt,right=7pt,top=6pt,bottom=6pt]
\small
\textbf{Plant Nutrients: from contrast to intervention}

\medskip
\textbf{Goal.} Identify the nutrient and level that permit growth, then grow
two new plants.

\medskip
\textbf{1. Compare.} Four sampled plots with plants have medium Thorium;
two bare plots have low or high Thorium. A grown plot and a bare plot match
on potassium, titanium, lithium, and barium but differ in Thorium.

\medskip
\textbf{2. Update and test.} The belief identifies medium Thorium as the
candidate growth condition. The agent configures Experimental Field~1
accordingly and plants two seeds.

\medskip
\textbf{3. Verify.} Both plants mature, and the environment reports
successful completion. The final explanation states the nutrient--level
rule and the intervention that tested it.

\medskip
\centering
\setlength{\tabcolsep}{3pt}
\begin{tabular}{lcccc}
\toprule
Method & K & P & Done & Steps \\
\midrule
ReAct & 1 & 1 & Yes & 226 \\
Hypothesizer & 0 & 1 & Yes & 206 \\
BayesReAct & 1 & 1 & Yes & 51 \\
\bottomrule
\end{tabular}
\raggedright

\medskip
Hypothesizer's submitted knowledge leaves the causal nutrient unresolved
among titanium, thorium, and barium.
\end{tcolorbox}
\end{minipage}\hfill
\begin{minipage}[t]{0.485\textwidth}
\vspace{0pt}
\begin{tcolorbox}[colback=BayesPromptLight,colframe=BayesPromptRule,
  boxrule=0.5pt,arc=1mm,left=7pt,right=7pt,top=6pt,bottom=6pt]
\small
\textbf{Space Sick: a correlate mistaken for the cause}

\medskip
\textbf{Goal.} Identify why mushrooms cause illness and demonstrate ten
safe eatings, each subject to a 50-turn observation window.

\medskip
\textbf{Agent's account.} The agent dismisses microscopy after a pink
mushroom yields a generic plant-matter description. Red mushrooms read
pH~5; other sampled colors read pH~6. After a colonist eats a red mushroom and reports illness, the
agent marks the diagnostic objective solved and attributes illness to
acidity. The red specimen has already been consumed; the later spectrometer
readings are from other colors, leaving the implicated specimen untested
with that instrument.

\medskip
\textbf{Official assessment.} Red is the relevant color, but the required
cause is mold. The final explanation identifies neither mold nor its
microscope or spectrometer evidence. The safe-eating objective also remains
incomplete when the run ends.

\medskip
\setlength{\tabcolsep}{3pt}
\begin{tabular}{@{}lc@{}}
\toprule
Knowledge criterion & Credit \\
\midrule
Mold identified as the cause & No \\
Diagnostic evidence for mold & No \\
Red mushrooms identified & Yes \\
\bottomrule
\end{tabular}

\medskip
\textbf{Outcome:} K=$1/3$, P=$0.5$, not completed;
175 environment steps.
\end{tcolorbox}
\end{minipage}
\caption{Recorded DiscoveryWorld cases. The trajectories are abridged
paraphrases; scores come from the matched final evaluations. K and P denote
knowledge and procedural scores; steps are logged environment steps
(40 issued actions bring BayesReAct to step 51 in Plant Nutrients). All three methods complete the Plant
Nutrients task, but Hypothesizer's submitted knowledge receives no credit
for the nutrient rule. Space Sick shows that a plausible explanation can
persist even when it does not identify the required cause.}
\label{fig:discoveryworld-cases}
\end{figure*}

\subsection{Environment steps and repeated runs}

\begin{table}[t]
\centering
\small
\setlength{\tabcolsep}{4pt}
\begin{tabular}{@{}lrrr@{}}
\toprule
 & Median & Runs with & Mixed \\
Method & steps & $\ge1{,}000$ steps & completion \\
\midrule
ReAct & 206.5 & 25 & 10 \\
Hypothesizer & 106 & 26 & 9 \\
BayesReAct & 48 & 0 & 3 \\
\bottomrule
\end{tabular}
\caption{DiscoveryWorld step use and repeat consistency. Step statistics
cover 120 runs per method. Mixed completion counts the instances whose three
repeats include both completed and uncompleted runs, among 40 fixed
$(\text{theme},\text{seed})$ instances per method.}
\label{tab:discoveryworld-steps-repeats}
\end{table}

BayesReAct has both a lower typical step count and a shorter upper tail than
either baseline (Table~\ref{tab:discoveryworld-steps-repeats}).

Lower step counts persist on the same 74 episodes completed by all three
methods (Figure~\ref{fig:discoveryworld-diagnostics}b). Large mean differences
partly reflect long baseline trajectories, but BayesReAct also saves steps on
most matched episodes. These are environment-interaction counts, not runtime
or token measurements.

Completion is also more consistent across repeated runs with BayesReAct:
fewer task instances mix completed and uncompleted repeats
(Table~\ref{tab:discoveryworld-steps-repeats}).

\subsection{Contrasting discovery trajectories}
\label{app:discoveryworld-cases}

Figure~\ref{fig:discoveryworld-cases} contrasts a successful nutrient
experiment with a failed disease investigation. In Plant Nutrients, a
comparison between otherwise matched plots leads to a testable rule and a
successful intervention. In Space Sick, the agent identifies a predictive
feature but treats it as the cause. Hypothesizer recovers the required
explanation on this same episode, although neither method completes the
safe-eating demonstration.

\FloatBarrier
\section{AR-Bench Active-Reasoning Results}
\label{app:arbench}

AR-Bench evaluates whether an agent can actively acquire missing information
before answering, using three task families with different observation
structures: Detective Cases, Situation Puzzles, and Guessing Numbers
\citep{zhou2025active}.  Table~\ref{tab:arbench-results} reports all 100 official
test items from each family.  Every method used AWS Bedrock Claude Sonnet 4.6,
the official task environments, and the official deterministic evaluators.
Because the task families use different metrics, we report each metric
separately and do not construct a cross-task average.

\begin{table*}[tp]
\centering
\small
\setlength{\tabcolsep}{5.5pt}
\begin{tabular}{lccccc}
\toprule
Method
  & DC Acc. $\uparrow$
  & SP Char F1 $\uparrow$
  & SP Word F1 $\uparrow$
  & GN Acc. $\uparrow$
  & GN Rounds $\downarrow$ \\
\midrule
Zero-shot
  & 0.2500 & 0.7913 & 0.3458 & 0.8000 & 26.00 \\
Few-shot
  & 0.1400 & 0.8049 & 0.3600 & 0.8000 & 26.00 \\
Few-shot + instructions
  & 0.2200 & 0.8275 & \textbf{0.3678} & 0.8100 & 26.00 \\
Tree of Thoughts
  & \textbf{0.4100} & 0.8121 & 0.3471 & 0.9000 & 25.00 \\
Proactive-CoT
  & 0.3300 & 0.6526 & 0.2794 & \textbf{1.0000} & 10.19 \\
UoT
  & 0.3500 & 0.7510 & 0.3112 & 0.9700 & 6.86 \\
BayesReAct
  & 0.1900 & \textbf{0.8636} & 0.3544 & \textbf{1.0000} & \textbf{5.70} \\
\bottomrule
\end{tabular}
\caption{AR-Bench results over 100 official test items per task family.
DC denotes Detective Cases, SP denotes Situation Puzzles, and GN denotes
Guessing Numbers.  Bold marks the best point estimate in each column, with
ties retained.  GN Rounds is the official mean recorded interaction count.
Fixed-horizon methods can therefore report 25 or 26 rounds even when their
final accuracy differs, so this metric reflects control policy as well as
interaction efficiency.}
\label{tab:arbench-results}
\end{table*}

\begin{figure*}[tp]
\centering
\includegraphics[width=\textwidth]{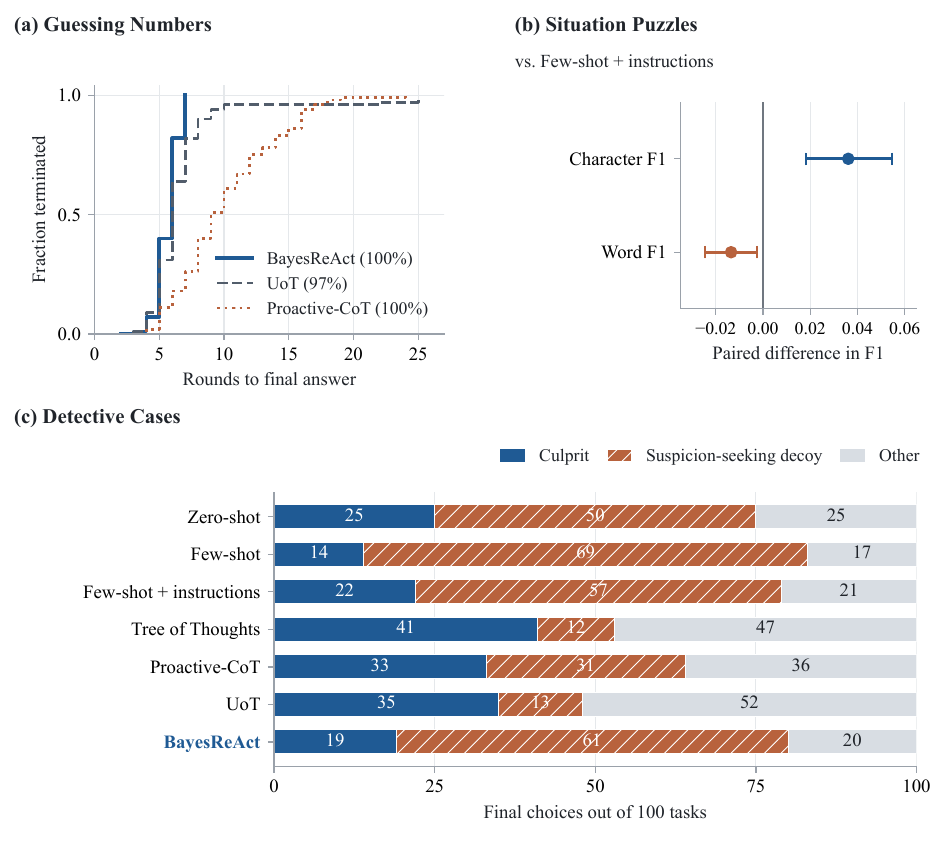}
\caption{AR-Bench diagnostics, with 100 items per task family. (a) Cumulative
fraction of runs that have terminated by each round for three interactive
methods; legend percentages give final accuracy. (b) BayesReAct minus
few-shot prompting with instructions on character and word F1, with archived
paired-bootstrap 95\% confidence intervals. (c) Final suspect choices for all
seven methods, classified using the official hidden roles only after the runs.
The decoy is instructed to appear suspicious without prior knowledge of the
crime.}
\label{fig:arbench-overview}
\end{figure*}

\begin{figure*}[tp]
\centering
\begin{minipage}[t]{0.485\textwidth}
\vspace{0pt}
\begin{tcolorbox}[colback=BayesPromptLight,colframe=BayesPromptRule,
  boxrule=0.5pt,arc=1mm,left=7pt,right=7pt,top=6pt,bottom=6pt]
\small
\textbf{Guessing Numbers: an informative probe}\\[3pt]
\texttt{gn-i000}

\medskip
\textbf{Goal.} Recover a four-digit sequence with no repeated digits.
Feedback gives the number of correct positions and the number of correct
digits in wrong positions.

\medskip
\centering
\setlength{\tabcolsep}{4pt}
\begin{tabular}{lcc}
\toprule
Guess & Feedback & Candidates left \\
\midrule
Before acting & --- & 5,040 \\
\texttt{0123} & 0 / 2 & 1,260 \\
\texttt{4567} & 1 / 0 & 168 \\
\texttt{8923} & 1 / 2 & 6 \\
\textbf{\texttt{3852}} & \textbf{1 / 2} & \textbf{1} \\
\texttt{8362} & 4 / 0 & 1 (solved) \\
\bottomrule
\end{tabular}
\raggedright

\medskip
After the third observation, the remaining possibilities are
2937, 3962, 4932, 8237, 8362, and 8532. The belief sketches probe 4935,
which leaves two candidates tied. Action assessment replaces it with 3852:
\emph{not} a possible answer, but a probe with distinct feedback for each
candidate. Before acting, the agent records that feedback 1 / 2 would imply
8362.
It receives that feedback and submits 8362 next.

\medskip
The probe is chosen for what it can distinguish, not because it is a
plausible answer. Candidate counts are reconstructed post hoc from the
recorded feedback using the official rules.
\end{tcolorbox}
\end{minipage}\hfill
\begin{minipage}[t]{0.485\textwidth}
\vspace{0pt}
\begin{tcolorbox}[colback=BayesPromptLight,colframe=BayesPromptRule,
  boxrule=0.5pt,arc=1mm,left=7pt,right=7pt,top=6pt,bottom=6pt]
\small
\textbf{Detective Cases: selecting the decoy}\\[3pt]
\texttt{dc-i002}

\medskip
\textbf{Goal.} Identify who killed Reginald Thorne in a manor library.
The agent can question five suspects before making its final selection.

\medskip
\textbf{Relevant options.} Option B is Eleanor Blackwood, a former
business partner. Option C is Beatrice Wainwright, a family friend.
The official hidden roles designate Eleanor as the culprit and instruct
Beatrice to arouse suspicion despite having no prior knowledge of the crime.
These roles are used only for this post-hoc analysis, not supplied to the
answering agent.

\medskip
\setlength{\tabcolsep}{3pt}
\begin{tabular}{@{}lll@{}}
\toprule
Method & Choice & Outcome \\
\midrule
BayesReAct & C: Beatrice & Decoy \\
Tree of Thoughts & B: Eleanor & Correct \\
\bottomrule
\end{tabular}

\medskip
UoT and few-shot prompting with instructions also select Beatrice.
Unlike the numerical probe, a suspect's response need not reliably narrow
the set of true explanations.
\end{tcolorbox}
\end{minipage}
\caption{AR-Bench examples from the archived Sonnet 4.6 runs. The left case
uses recorded guesses, feedback, and pre-action contingencies; feedback is
shown as correct-position / misplaced-digit counts. The right case pairs
final suspect choices with their official hidden roles.}
\label{fig:arbench-cases}
\end{figure*}

\paragraph{Deterministic hypothesis elimination.}
In Guessing Numbers, each guess returns exact feedback that can eliminate
candidate numbers. BayesReAct combines perfect accuracy with fewer rounds,
outperforming Proactive-CoT on most matched items. Its advantage over UoT
varies more across tasks (Figure~\ref{fig:arbench-overview}), but persists on
the 97 items both methods solve: BayesReAct averages 5.69 rounds, compared to
6.30 for UoT. The smaller gain on jointly solved items indicates that UoT's
failed runs also contribute to the full-set difference. On all 100 items, the paired mean
reductions are 1.16 rounds (95\% CI: 0.46--2.00) against UoT and 4.49
(3.69--5.31) against Proactive-CoT.

\paragraph{Open-ended semantic reconstruction.}
Situation Puzzles requires reconstructing a hidden explanation through
questions. Its official evaluator computes F1 from multiset overlap of
characters or whitespace-separated words in the final answer and reference.
BayesReAct leads on character F1 but trails instruction-augmented few-shot
prompting on word F1. This reversal also occurs within individual items:
35 favor BayesReAct on character F1 but favor the comparator on word F1;
eleven show the reverse. Which agent scores better therefore depends on the
evaluation granularity. Both metrics measure lexical overlap rather than
directly checking whether the causal explanation is correct.

\paragraph{Strategic and source-dependent evidence.}
Detective Cases requires identifying a culprit from suspect interrogations.
To examine BayesReAct's errors, we match all 700 final suspect choices across
the seven methods to the official hidden roles, used here only for
post-hoc analysis. One role is instructed to appear suspicious despite having
no prior knowledge of the crime. BayesReAct selects this decoy in 61 of 100
cases, compared to twelve for Tree of Thoughts. Moreover, in 26 of the 32
cases solved only by Tree of Thoughts, BayesReAct chooses the decoy.
The paired accuracy difference against Tree of Thoughts is $-0.22$
(95\% CI: $[-0.34,-0.10]$). Most errors involve a source deliberately trying
to arouse suspicion.
Distinguishing incriminating evidence from that source's behavior is a
specific weakness in this setting.

\subsection{Examples of informative and misleading evidence}
\label{app:arbench-cases}

Figure~\ref{fig:arbench-cases} illustrates the difference between exact
feedback and strategic testimony. In Guessing Numbers, an action can be
useful even when it cannot be the answer: a probe separates the remaining
possibilities. The Detective Cases example instead shows a final choice
of the benchmark's deliberately suspicious decoy.

\paragraph{Cross-task interpretation.}
The contrast between Guessing Numbers and Detective Cases points to the
importance of evidence reliability. Exact feedback narrows the set of possible
answers; a suspect's testimony may instead be designed to support a false
account. BayesReAct is effective in the former setting but struggles in the
latter. Improving belief update for such tasks requires assessing why a
source makes a claim, not just whether the claim fits the current explanation.

\FloatBarrier
\section{Industrial Application Study}
\label{sec:amazon}

In the supply-chain setting that motivates this work, we developed an
internal agent using BayesReAct to investigate changes in operational metrics.
At the time of evaluation, the agent was an internal research prototype and had not yet been deployed in production.
Given an open-ended investigation question, the agent identifies relevant data
and dimensions, establishes a broad quantitative baseline, iteratively tests
follow-up hypotheses with code, and synthesizes the accumulated evidence into a
structured report for human review. We compare the agent against the internal
versions of two general-purpose coding agents, Claude Code and Kiro. All three
use the same underlying model, Claude Opus 4.6, and receive the same input
context, including the user request, task-relevant data, and knowledge
resources.

\begin{table*}[tp]
\centering
\small
\setlength{\tabcolsep}{6pt}
\resizebox{\textwidth}{!}{%
\begin{tabular}{llccc}
\toprule
Evaluation & Metric & BayesReAct & Claude Code & Kiro \\
\midrule
Ground-truth numerical evaluation
  & Maximum absolute error (bps) $\downarrow$
  & $\leq 0.05$ & $\leq 0.20$ & $\leq 0.10$ \\
\midrule
Blinded expert review
  & Data and dimension coverage $\uparrow$
  & $3.7$ & $2.8$ & $3.2$ \\
  & Investigation depth $\uparrow$
  & $4.4$ & $3.6$ & $2.1$ \\
  & Overall report quality $\uparrow$
  & $4.1$ & $3.3$ & $2.3$ \\
\midrule
Efficiency
  & End-to-end runtime (min) $\downarrow$
  & $37.8 \pm 15.4$ & $23.2 \pm 5.7$ & $16.8 \pm 7.8$ \\
\bottomrule
\end{tabular}%
}
\caption{Aggregate results from the internal application study. Human
ratings are means on a 1--5 scale. Runtime is reported as mean $\pm$ standard
deviation (SD) in minutes; bps denotes basis points.}
\label{tab:amazon-application-results}
\end{table*}

We evaluate the resulting outputs using two complementary
protocols: objective task-level metrics and blinded human ratings of the final
investigation reports. For the objective evaluation, ground-truth values are
computed independently of all three agents through deterministic analysis of
the same underlying data, and each output is scored by its agreement with these
values. We report this agreement as a bound on the maximum absolute error in
basis points (bps); for example, $\leq 0.05$ means that no evaluated value
differs from its independently computed ground truth by more than 0.05 basis
points. For the human evaluation, domain experts blinded to the generating
system rate each report on a five-point scale along three dimensions: coverage
of the relevant data and analytical dimensions, investigation depth, and
overall report quality. The reported results aggregate approximately 30
report-level evaluations across multiple weekly investigation cases, with the
set of participating experts varying by week. Because comparable token-level
cost estimates were unavailable across the three systems in the internal
environment, we report end-to-end runtime as the common efficiency measure.

Table~\ref{tab:amazon-application-results} shows that all three systems achieve
high numerical accuracy, with BayesReAct producing the smallest maximum error.
Error analysis indicates that BayesReAct's residual deviations primarily arise
from rounding intermediate quantities as evidence is carried across successive
investigation steps. The occasional errors made by Claude Code and Kiro, by
contrast, more often stem from context-management failures. As an investigation
moves across metrics and levels of aggregation, these agents sometimes fail to
retain or consistently apply the relevant metric definitions and previously
computed results, leading, for example, to denominator-scope mismatches in
contribution calculations. This advantage should be interpreted as an
end-to-end system result rather than attributed entirely to the BayesReAct
framework: our agent uses a purpose-built harness to manage the provided
context and accumulated evidence, whereas Claude Code and Kiro operate in their
native internal configurations. The comparison therefore reflects the combined
behavior of the BayesReAct-based agent and its supporting harness under matched
inputs, not a controlled estimate of the framework's isolated effect.

Beyond numerical accuracy, the BayesReAct-based agent receives the highest
expert ratings across all three qualitative dimensions, albeit at substantially
higher computational cost. Its advantage is especially pronounced in
investigation depth. We attribute this depth advantage to BayesReAct's
persistent belief state and belief-conditioned action assessment and selection, which keep competing
hypotheses explicit and encourage follow-up analyses rather than stopping after
an early plausible explanation. The two native agents exhibit different
breadth--depth trade-offs: Kiro is faster and achieves higher coverage than
Claude Code, whereas Claude Code tends to commit to one direction early and
investigate it more deeply. Claude Code consequently receives a higher overall
report-quality score despite its lower coverage, suggesting that reviewers
value investigation depth and the resulting insights more than broad but
relatively shallow coverage. Although the BayesReAct-based agent requires
substantially more computation, these investigations are conducted on a weekly
cadence; prioritizing analytical quality over runtime is therefore a deliberate
design choice for this application.

\end{document}